%% file: main.tex
\pdfoutput=1
\documentclass[letterpaper,journal]{IEEEtran}
\usepackage{amsmath,amsfonts,amssymb}
\usepackage{array}
\usepackage{textcomp}
\usepackage{stfloats}
\usepackage{verbatim}
\usepackage{graphicx}
\usepackage{capt-of}
\usepackage{tikz}
\usetikzlibrary{arrows.meta,calc,positioning,decorations.pathreplacing}
\usepackage{cite}
\usepackage[dvipsnames]{xcolor}
\usepackage{booktabs}
\usepackage{tabularx}
\usepackage{comment}
\usepackage[hyphens]{url}
\usepackage[breaklinks,hidelinks]{hyperref}
\renewcommand{\IEEEPARstart}[2]{#1#2}
\begin{document}
\bstctlcite{IEEEexample:BSTcontrol}

\title{PACT: Learning Perceptive Humanoid Traversal\\ through Contact and Path Composition}

\author{Yoontae Cho$^{*1}$, Junhyek Han$^{*1}$, and Beomjoon Kim$^{1}$%
\thanks{$^{*}$Equal contribution. Corresponding author: Beomjoon Kim.}%
\thanks{$^{1}$Korea Advanced Institute of Science and Technology (KAIST) {\tt\{yoontae.cho, junhyek.han, beomjoon.kim\}@kaist.ac.kr}}%
}

\markboth{}{}

\IEEEaftertitletext{%
\vspace{-1.8\baselineskip}%
\centering
\begin{tikzpicture}
\node[inner sep=0pt, anchor=south west] (img) {\includegraphics[width=\textwidth]{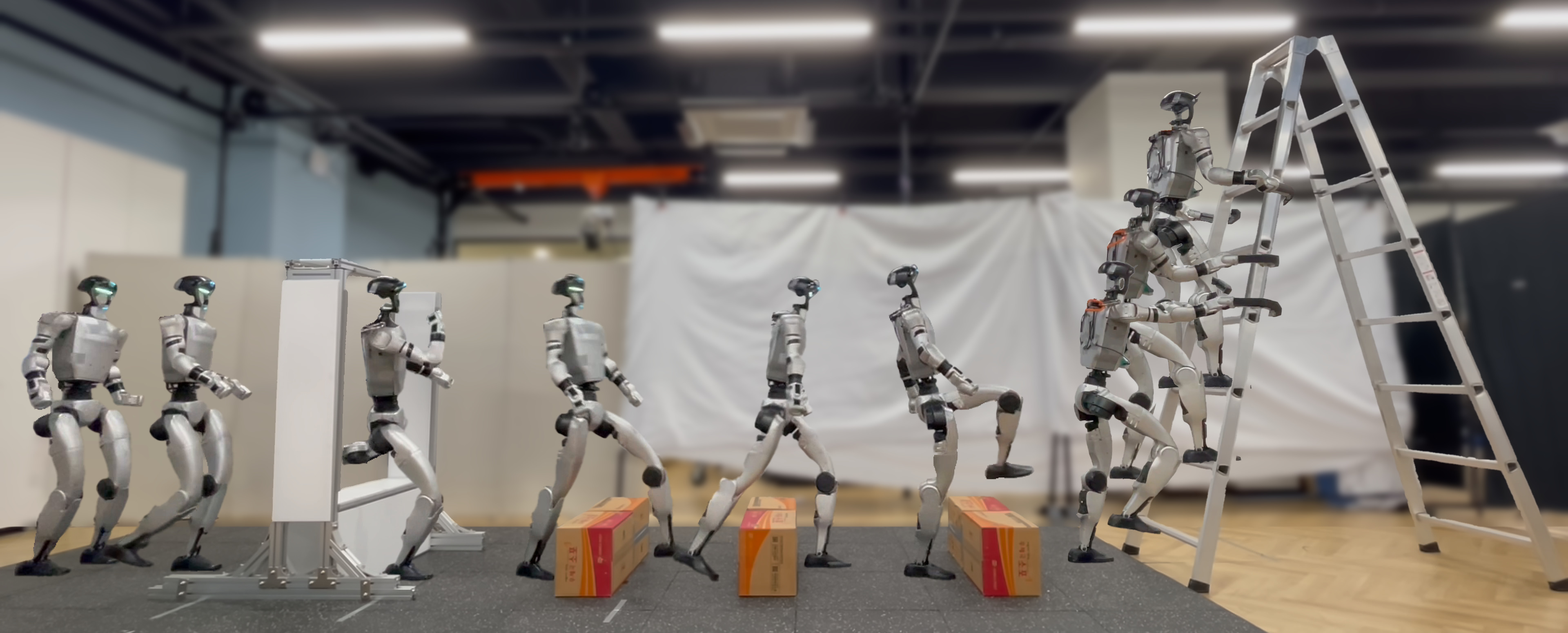}};
\begin{scope}[x={(img.south east)}, y={(img.north west)}, every node/.style={anchor=north, inner sep=2pt, font=\footnotesize}]
\node at (0.16,0) {(a) Window};
\node at (0.50,0) {(b) Hurdles};
\node at (0.84,0) {(c) Ladder};
\end{scope}
\end{tikzpicture}
\captionof{figure}{A Unitree G1 traverses three scenes that constrain its whole body.
(a) At a window, the legs must clear the sill and the head must clear the lintel.
(b) On a hurdle course, the legs must clear the hurdles and the feet must land in the gaps between them.
(c) On a ladder, the hands must hold the rails and the feet must land on the rungs.}
\label{fig:teaser}
\vspace{1.0\baselineskip}%
}

\maketitle

\newcommand{\intuitionfigure}{%
\begin{figure}[t]
\centering
\includegraphics[width=\columnwidth]{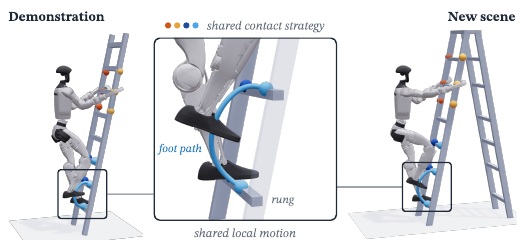}
\caption{Motions on different ladders share a contact strategy and local motion patterns.
On the demonstrated straight ladder (left) and on an A-frame ladder (right), the hands and feet (dots, one color each) touch the same types of parts at different locations.
Near the rungs (center), a foot moves in a similar direction on both, swinging outward and up before it lands on the next rung.}
\label{fig:intuition}
\end{figure}%
}

\AddToHook{env/abstract/end}{\href{https://yoontaecho.github.io/pact/}{\textcolor{blue}{Project website}}.}
\input{sec/0_abstract}

\makeatletter\@IEEEtranneedspace{4.5\baselineskip}{\relax}\makeatother
\input{sec/1_intro_v15}

\begin{figure*}[t]
\centering
\includegraphics[width=\textwidth]{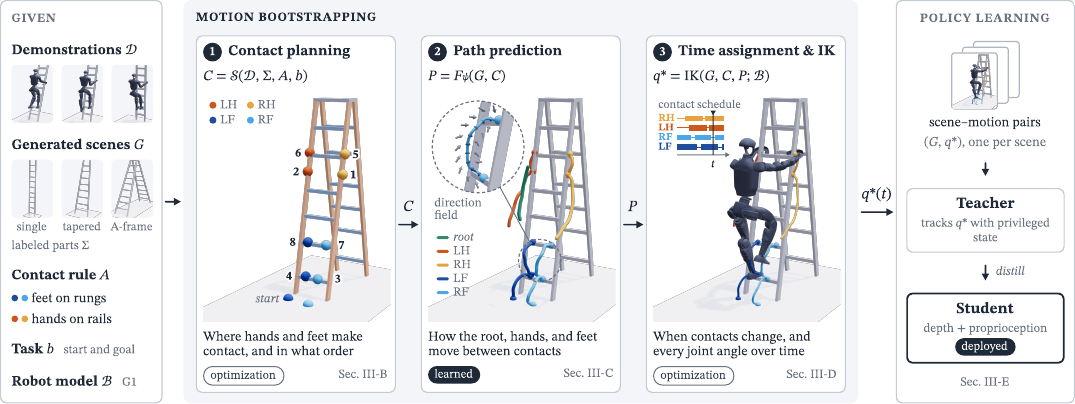}
\caption{Overview of PACT.
\textbf{Motion bootstrapping} constructs a whole-body reference in three stages:
(1) \textbf{contact planning} decides which scene parts the hands and feet touch, in what order, and where;
(2) \textbf{path prediction} traces the paths of the root, hands, and feet between the contacts with a learned direction field;
(3) \textbf{time assignment and IK} set the time of the contacts and paths by a rule, then solve for the root pose and joint angles.
\textbf{Policy learning} trains a teacher to track the references and distills it into a student that acts from depth and proprioception.
The illustrated A-frame ladder is absent from the demonstrations.}
\label{fig:overview}
\end{figure*}

\input{sec/2_related_v4}
\input{sec/3_method_v3}

\input{sec/4_experiments_v3}
\input{sec/5_discussion}

\bibliographystyle{IEEEtran}
\bibliography{main}

\end{document}

%% file: sec/0_abstract.tex
\begin{abstract}
To work in human environments, humanoid robots must traverse scenes that constrain the whole body, such as ladders, hurdle courses, and windows.
Since such traversal is hard to learn from a sparse task reward, tracking demonstrations with reinforcement learning has emerged as a promising alternative.
However, demonstrations are scene-specific and costly, and policies trained on a few generalize poorly to unseen geometries.
To address this, we propose Path and Contact for Traversal (PACT), which generates new reference motions for many training scenes from a few demonstrations.
It builds on the intuition that motions in such scenes share which types of scene parts the hands and feet touch, in what order, and how the body moves near them.
Given a scene with labeled parts, PACT first composes short demonstrated contact sequences and optimizes the contact locations.
It then predicts the hand, foot, and root paths between contacts with a scene-conditioned direction field learned from the demonstrations.
Lastly, whole-body inverse kinematics turns the contacts and paths into reference motions.
Policies trained on these new references generalize to unseen scenes, including those requiring longer contact sequences than demonstrated.
We validate our system by transferring the perceptive policies to a real Unitree G1.
\end{abstract}

%% file: sec/1_intro_v15.tex
\section{Introduction}
\label{sec:intro}

\IEEEPARstart{T}{o} replace human labor, humanoid robots must traverse environments designed for humans.
Unlike flat ground or stairs, which primarily constrain foot placement, environments such as those in Figure~\ref{fig:teaser} constrain where a robot can place its hands and feet and what the rest of its body must clear.
For example, the robot may need to crouch to fit through a window, adjust its stride to clear hurdles, or coordinate its hands and feet on a ladder.
Even within the same \emph{scene class}, such as ladders, these constraints vary with the geometry, so the robot must perceive each scene and produce a whole-body motion that satisfies them.

Such a whole-body motion is hard for reinforcement learning (RL) to discover from a standard task reward, which specifies the goal but not how the body should move.
Alternatively, tracking a reference motion, such as a recorded demonstration, gives a dense reward that specifies the motion itself, so RL only has to learn to follow it~\cite{peng2018deepmimic,wu2026php,chen2026llp,zhao2026ladderman}.
With enough diverse reference motions, a single tracking policy can perform a wide range of whole-body motions~\cite{luo2025sonic}.

However, each demonstration is scene-specific.
Recording both the motion and its scene is costly~\cite{xu2025parc,ma2026passage}, limiting the demonstrations to a few scenes.
Policies trained on them struggle when the geometry changes substantially (Section~\ref{sec:sim}).
Our goal is therefore to generate reference motions from a few demonstrations for diverse training scenes of the same class.
The key challenge here is to find a representation that captures what motions share across a scene class, yet retains enough information to construct a whole-body motion for each scene.

One naive approach is to train a motion generator~\cite{ma2026passage,zhang2026wholebody,xu2025parc} to predict whole-body poses from the scene geometry.
These poses leave implicit where the robot places its hands and feet and what the rest of its body must clear.
The generator must therefore learn both of these from data, and a few demonstrations often cover too few geometries for that (Section~\ref{sec:sim}).
Another approach is to retarget a demonstrated motion to a new scene~\cite{yang2025omniretarget} by preserving spatial relations between the robot and nearby surfaces, even for links that do not make contact.
However, these relations can conflict as the geometry changes.
On a ladder with wider rung spacing, for example, keeping the knee near one rung can prevent the foot from reaching its target on another.
This approach also keeps the original contact sequence, ruling out scenes that need a longer one, such as a ladder with more rungs or a course with more hurdles.

\intuitionfigure
Our intuition is that what motions share across a scene class is a contact strategy and local motion patterns, not whole-body poses.
On both ladders in Figure~\ref{fig:intuition}, the hands hold the rails and the feet step from rung to rung in the same order, although the number and locations of the contacts differ.
Near these parts, the hands and feet also move in much the same way; a foot, for example, swings outward and up before it lands on the next rung.

Building on this intuition, we propose Path and Contact for Traversal (PACT), which bootstraps a few demonstrations into reference motions for training scenes.
PACT represents a motion not by whole-body poses but by a sequence of contacts and the paths of five effectors (the hands, feet, and root) between the contacts.
The root specifies the overall motion of the body.
This abstract representation captures what motions share across a scene class and leaves out the joint angles, which change with every scene.
It thus generalizes better from a few demonstrations, yet retains enough information to construct a whole-body motion for each scene.

With this representation, PACT plans the contacts and learns only the paths, not whole motions.
For each training scene with labeled parts, it repeats and joins short demonstrated contact sequences and places each contact on a part of the same type (Figure~\ref{fig:overview}).
The plan can thus be longer than any demonstrated sequence when the scene requires it.
Unlike a contact sequence, a demonstrated path does not fit a new scene, because its shape depends on the scene geometry.
However, near the same type of scene part, an effector still moves in a similar direction (Figure~\ref{fig:intuition}).
PACT therefore learns a direction field~\cite{khansari2011seds,nawaz2024neuralode}, which uses the local geometry and the planned contacts to predict this direction.
Local geometry is similar across a scene class, so each point of a demonstrated path is a training example that also applies in other scenes.
As a result, a few demonstrations are enough to learn the field.
PACT traces each path by following the field.

Given the contacts and paths, PACT assigns time by a rule, because a few demonstrations are not enough to learn the timing together with the paths (Section~\ref{sec:components}).
Finally, whole-body inverse kinematics (IK)~\cite{carpentier2018multicontact} solves for the root pose and joint angles that follow the timed contacts and paths, while penalizing collisions with the scene.

We use the resulting scene--motion pairs to train a perceptive policy that operates without reference motions at deployment.
Policies trained on PACT's reference motions traverse a wider range of unseen scenes than policies trained on references from a learned motion generator or retargeting (Section~\ref{sec:sim}), including scenes that need a longer contact sequence than any demonstration (Section~\ref{sec:hurdle-sequence}).
The policies also transfer to a real Unitree G1, which climbs a ladder, crosses a hurdle course, and passes through a window using only onboard sensing (Section~\ref{sec:real}).

%% file: sec/2_related_v4.tex
\section{Related Work}
\label{sec:related}

\subsection{Perceptive Humanoid Control}
Perceptive humanoid policies are trained either with task rewards alone or by tracking a reference motion.
Task rewards alone suffice when the scene constrains mainly the feet~\cite{zhuang2024parkour,wang2025beamdojo} or when the robot only has to avoid obstacles~\cite{xue2026collisionfree}.
For whole-body skills, recent work either trains a teacher for each skill with a specially designed progress reward~\cite{wang2026apex} or tracks a reference motion~\cite{wu2026php,chen2026llp,zhuang2026wholebodyparkour}.
However, a tracking policy covers only scenes close to those of its reference motions.
Light-Loco-Parkour~\cite{chen2026llp} widens this range by raising the obstacle and its reference together in small steps, which extends the references only to taller obstacles.
LadderMan~\cite{zhao2026ladderman} instead adapts the contact targets of a single reference motion to each ladder, while the rest of the motion still follows that reference.
The range of ladders it traverses therefore remains limited.
We instead build a whole-body reference motion for every training scene, including vertical ladders.

\subsection{Reference Motions for New Scenes}
Prior work produces a motion for a new scene from demonstrations in three ways.
It learns to generate the whole motion, adapts one whole demonstration, or joins demonstrated segments.

\textbf{Motion generation.}
Scene-conditioned generators learn how whole-body motion changes with the scene~\cite{ma2026passage,wang2026vlk,olkin2026generate}.
This takes large-scale motion data, captured~\cite{ma2026passage} or synthesized~\cite{wang2026vlk,olkin2026generate}.
These generators therefore cannot be used directly with only a few demonstrations.
Prior work either guides a pretrained motion prior with constraints written for each task~\cite{jayanti2026higennto} or enlarges the data with motions optimized for varied terrain and tracked by a policy trained in simulation~\cite{xu2025parc,zhang2026wholebody}.
PACT instead does not learn the whole motion: it plans the contacts and learns only the paths between them, as a direction field that a few demonstrations suffice to train.

\textbf{Retargeting and composition.}
Retargeting adapts one whole demonstration to the new scene~\cite{wang2026perceptivebfm}.
OmniRetarget~\cite{yang2025omniretarget} does so frame by frame with an interaction mesh~\cite{ho2010interaction}, which preserves the spatial relations between the body and the nearby scene.
However, a contact is kept only as one of these relations: no cost or constraint places a hand or foot on the part it should touch.
After a large scene change the relations cannot all be kept, so the hand or foot may miss that part.
A retargeted motion also keeps the contact sequence of its demonstration, so it cannot serve a scene that needs a longer sequence.
Composition instead adds contacts by joining demonstrated segments~\cite{wu2026php,lin2026humanoidmimicgen}, but each segment fits only the geometry it was recorded on.
PACT plans the contacts before the motion and places each on its part, so it can serve a scene that has different geometry and also needs a longer contact sequence.

\subsection{Contact Planning}
Prior work that decides the contacts before the motion differs in where the contacts come from and in what produces the motion between them.

\textbf{Search and language models.}
Multi-contact planners search for a contact sequence under reachability and balance tests~\cite{escande2013contact,vaillant2016ladder}.
Given the sequence, trajectory optimization then produces a dynamically feasible motion~\cite{carpentier2018multicontact,gonzalez2026confined}.
Recent planners have a language model propose the contacts and revise them after kinematic checks~\cite{taouil2026motiondisco,kim2026cotamp}.
PACT instead composes and places demonstrated contact sequences, because scenes of the same class share the demonstrated strategy.

\textbf{Contacts as policy inputs.}
Other methods give the contacts to an RL policy.
Some add contact labels to a reference motion that the policy tracks~\cite{yu2026omnicontact}.
WoCoCo~\cite{zhang2024wococo} instead rewards a contact sequence designed by hand for each task, and He et al.~\cite{he2026attention} learn a planner that selects the contacts on a height map.
In these two, a new scene has no reference motion, so the motion between the contacts is left to the policy.
PACT instead builds this motion for each new scene as a whole-body reference that the policy tracks.

\textbf{Contacts from recorded motion.}
Character-animation methods take the contacts from recorded motion, as PACT does.
Tonneau et al.~\cite{tonneau2016contact} move the contacts that an edited scene invalidates, and Kang and Lee~\cite{kang2017contactgraph} join clips cut at contact changes into a new contact sequence.
Both choose the contact positions without considering the type of part and deform the recorded whole-body motion between them.
PACT instead keeps each contact on the same type of part as in the demonstrations and predicts the paths between the contacts with a learned direction field.

%% file: sec/3_method_v3.tex
\section{Method}
\label{sec:method}

\providecommand{\methodfig}[2]{%
  \IfFileExists{#1}{\includegraphics[width=#2]{#1}}%
  {\fbox{\parbox[c][2.5cm][c]{\dimexpr#2-2\fboxsep-2\fboxrule\relax}{\centering\footnotesize\texttt{\detokenize{#1}} (to be exported)}}}}

\subsection{Overview}
We consider a humanoid that traverses a static, rigid scene using its hands and feet for contact.
A \emph{scene class} is one kind of scene, such as ladders, hurdle courses, or windows.
Our goal is to train a policy for each scene class that traverses unseen scenes from onboard depth and proprioception in response to a binary walk/stop signal.
For each scene class, we are given $N$ demonstrations $\mathcal D$, a robot model $\mathcal B$, a procedural scene generator, and a training simulator.
A scene has a geometry $G$ and a part segmentation $\Sigma$, which divides $G$ into parts labeled by type, such as rung, rail, or floor.
A demonstration $\mathcal D_i$ pairs a scene $(G_i,\Sigma_i)$ with a robot motion $q_i(t)$ and the contact labels of its hands and feet.
From the demonstrations of a scene class we obtain its \emph{contact rule} $A$, the types of part that each hand and foot may touch.

We divide the problem in two.
\emph{Motion bootstrapping} generates reference motions for new scenes from the demonstrations, and \emph{perceptive policy learning} trains a policy on the resulting scene--motion pairs (Section~\ref{sec:policy}).
The inputs of motion bootstrapping are a new scene $(G,\Sigma)$, which must be traversable under $A$, and a task $b$, which specifies where the robot stands at the start and at the goal.
On a ladder, the robot climbs to a rung given in $b$, turns back, and returns to the floor.
We seek a reference $q^*(t)$ that reaches the goal using contacts permitted by $A$, respects the robot's kinematic limits, and avoids unintended collisions.

PACT builds each reference in three stages (Figure~\ref{fig:overview}).
Contact planning produces a contact plan $C=\mathcal S(\mathcal D,\Sigma,A,b)$ (Section~\ref{sec:contacts}).
Path prediction produces paths $P=F_\psi(G,C)$ for the root, hands, and feet (Section~\ref{sec:paths}).
Time assignment and IK set the timing by a rule and solve for the whole-body reference $q^*=\operatorname{IK}(G,C,P;\mathcal B)$ (Section~\ref{sec:ik}).

\subsection{Contact Planning}
\label{sec:contacts}

A \emph{contact} $(e,r,u)$ places a hand or foot $e$ at a position $u$ on a scene part $r$.
The contact rule $A$ must allow the type of $r$ for $e$, such as a rung for a foot or a rail for a hand.
A contact is made once and held until it is released, and each hand or foot holds at most one contact at a time.
A \emph{support set} $S$ is the set of all contacts held at one moment.
As in multi-contact planning~\cite{escande2013contact,carpentier2018multicontact}, a \emph{contact plan} $C=(S_1,\ldots,S_K)$ is a sequence of support sets with $S_k\neq S_{k+1}$.
The plan lists the support set before and after each move, not the stance during it, such as single support in mid-step, and it has no durations.
Each demonstration gives a plan on its own scene.

Without positions, a support set reduces to a \emph{support pattern}: which hands and feet touch which types of part.
Scenes of the same class share these patterns and the short pattern sequences with which the robot climbs up or down one rung or crosses one hurdle or window.
The planner repeats and joins these demonstrated sequences from the start to the goal.
The result can be longer than any demonstrated sequence.
Several sequences can fit one scene, for example with different numbers of walking steps.
Among them, a branch-and-bound search with a fixed budget looks for the one whose realization, described next, is closest to the demonstrations.

To realize a sequence as a contact plan, the planner computes the positions of all its contacts together in one convex optimization.
Its constraints keep each contact on its part, fix the start and goal contacts given by $b$, and keep the feet a margin away from obstacles.
Its cost keeps the offsets of each contact from nearby parts and from other contacts as close as possible to the demonstrated ones.
Unlike positions, these offsets carry over when the scene changes.
When not all offsets can be kept, each contact still stays on its part.

\subsection{Path Prediction with a Direction Field}
\label{sec:paths}

A contact plan fixes where the robot makes contact, but not how it moves between contacts.
We therefore predict a path from start to goal for each of the five effectors: the root, both hands, and both feet.
The path of a hand or foot consists of \emph{segments} bounded by consecutive contacts.
The root makes no contact, so its path is a single segment between its start and goal positions.
A hand that makes no contact, as on a hurdle course, likewise has a single segment.
On a ladder, the root segment is split where the robot turns back.

\begin{figure}[t]
\centering
\methodfig{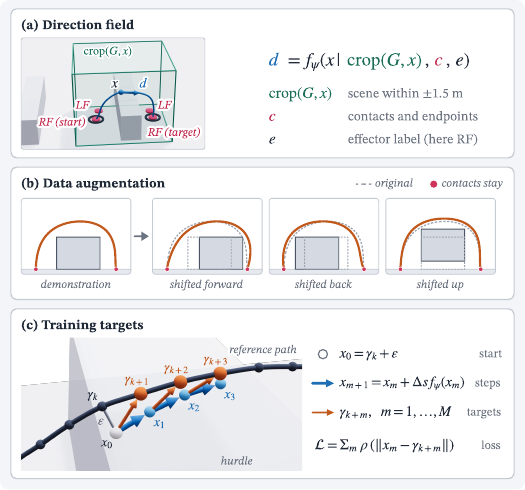}{0.95\columnwidth}
\caption{The direction field and its training, shown on a hurdle.
(a) The inputs and the output of the field at a query point $x$.
(b) Augmented demonstrations (schematic, translations enlarged).
(c) A training rollout and its reference points.}
\label{fig:field}
\end{figure}

\textbf{Direction field.}
The paths must adapt to a new scene, yet be learned from a few demonstrations.
Our insight is that, from any given point, the direction in which an effector should move depends mainly on the nearby geometry and on where the effector is heading.
A model therefore predicts this direction at a query point $x$ on a segment, $d=f_\psi(x\mid\operatorname{crop}(G,x),c,e)$ (Figure~\ref{fig:field}a).
Here, $\operatorname{crop}(G, x)$ is the scene within $\pm1.5$\,m of $x$, given as occupied voxels, $c$ contains the planned contact points and the endpoints $p^-$ and $p^+$ of the segment, and $e$ identifies the effector.
A Point Transformer V3-based encoder~\cite{wu2024ptv3} extracts geometry features from the voxels, and a prediction head maps them to the direction.
The model gives a direction at any point in space, which makes it a \emph{direction field}, and following it step by step traces a path.

\textbf{Training and tracing.}
The field is trained on segments from the demonstrations for its scene class and their augmentations.
In an augmented demonstration, every scene part other than the ground is translated randomly by up to 5\,cm along each axis, a contact on a translated part moves with it, and the demonstrated trajectories are warped to follow (Figure~\ref{fig:field}b).
Each segment is resampled every $\Delta s=5$\,cm of arc length into reference points $\gamma_k$.
Since a path is traced by following the field for many steps, we train the field by unrolling it (Figure~\ref{fig:field}c).
A rollout starts at $x_0$, a small random offset away from a reference point $\gamma_k$, and takes $M$ steps $x_{m+1}=x_m+\Delta s\,f_\psi(x_m\mid\cdot)$.
A Huber loss compares each rollout point $x_m$ with the reference point $\gamma_{k+m}$.
For a new scene, each segment is traced in the same way, from $p^-$ in steps of $\Delta s$ until it reaches $p^+$.
Near $p^+$, a unit vector toward $p^+$ is added to the predicted direction, in both training and tracing, so that the segment arrives at $p^+$.
Joining the traced segments of each effector gives the five paths $P=F_\psi(G,C)$.

\subsection{Time Assignment and Whole-Body IK}
\label{sec:ik}

\begin{figure}[t]
\centering
\methodfig{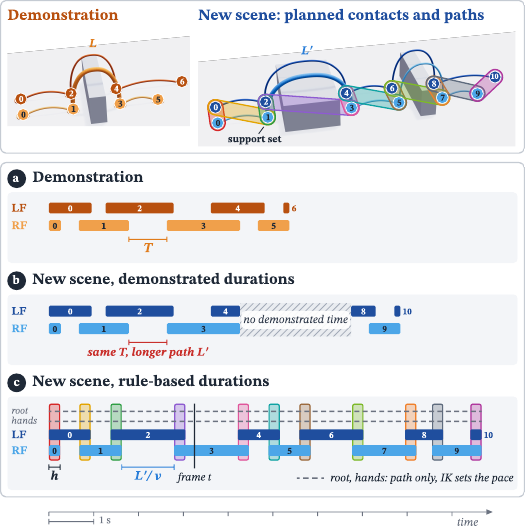}{\columnwidth}
\caption{Time assignment for a contact plan, shown on a hurdle course.
Top: the demonstration, and the planned contacts and paths on a new scene, with its support sets colored.
(a) The durations of the demonstration.
(b) The same durations on the new plan: a longer path $L'$ is covered in the same time $T$, and the added step and hurdle have no duration.
(c) The durations set by the rule.}
\label{fig:timing}
\end{figure}

\begin{figure}[t]
\centering
\methodfig{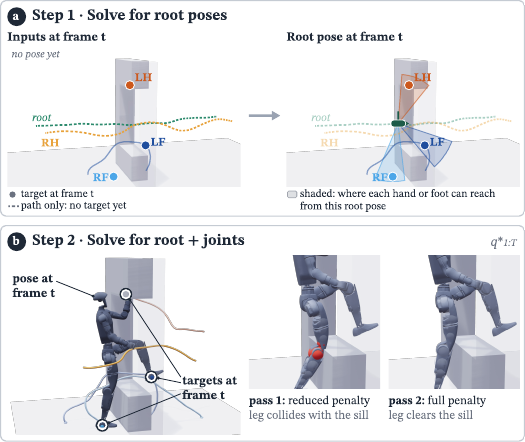}{\columnwidth}
\caption{Whole-body IK in two steps, shown on a window crossing.
(a) Step 1 solves for the root pose at frame $t$ so that every timed target lies within reach of its limb (shaded).
(b) Step 2 solves for the root poses and joint angles of all frames together; collisions are penalized in two passes, which moves the leg out of the sill.}
\label{fig:ik}
\end{figure}

The contact plan $C$ and the paths $P$ give positions only, whereas tracking needs a robot configuration at every time step.
The third stage therefore first assigns a time to the contact plan and the paths (Figure~\ref{fig:timing}) and then solves for the root poses and joint angles with IK (Figure~\ref{fig:ik}).

\textbf{Time assignment.}
Time could be learned together with the paths, by a single model that directly predicts the positions of all five effectors at every time step.
Such a model must learn where each effector goes and when it moves relative to the others.
A few demonstrations are not enough to learn both reliably, and most of the resulting references fail to traverse the scene (Section~\ref{sec:components}).
We instead assign the time by a rule.
The contact plan already gives the order in which the effectors move, so the rule only has to set the durations.

These durations cannot be taken from a demonstration, because a path of a different length would be covered in the same time and an added step has no demonstrated duration (Figure~\ref{fig:timing}a,b).
The rule computes them from the path lengths (Figure~\ref{fig:timing}c).
Each \emph{transition}, the change from one support set to the next, lasts the length of its longest swing path divided by a nominal speed $v$, clipped to $[T_{\min},T_{\max}]$.
Each support set is held for a fixed time $h$.

Sampled at a fixed frame rate, the resulting schedule gives the hands and feet \emph{timed targets}.
A hand or foot in contact stays at its contact, and one that swings within a transition moves along its path at constant speed.
A segment that spans several transitions, such as the root's or a free hand's, has no timed target.
The schedule fixes only when such a segment starts and ends, and IK determines the progress along it.

\textbf{Whole-body IK.}
IK computes the root pose and the joint angles of every frame in two steps.
Step~1 solves for the root pose of each frame, so that the root follows its path and every timed target is within reach of its limb.
To measure reach, we sample in advance the positions that each limb can attain and penalize the distance from a target to them.
Step~2 starts from these root poses and solves for the root poses and joint angles of all frames jointly.
Its cost tracks the timed targets and keeps the effectors without a timed target near their paths.
It also favors smooth motion and penalizes joint-limit violations and collisions.
We solve Step~2 in two passes, with a reduced and then the full collision penalty, because a single pass results in jerky motion.

\subsection{Perceptive Policy Learning}
\label{sec:policy}

On the resulting scene--motion pairs, we follow the teacher--student framework of PHP~\cite{wu2026php}.
We first train a privileged teacher to track each reference motion in its corresponding scene.
The three scene classes share the core tracking rewards and penalties.
We then use DAgger~\cite{ross2011dagger} to train a student to imitate the teacher's actions from proprioception, depth, and a binary walk/stop signal.
To account for the gap between the teacher's privileged inputs and the student's onboard observations, we also train the student with PPO~\cite{schulman2017ppo} to optimize task performance directly.
At deployment, the student runs without reference motions, using onboard proprioception and depth maps estimated from stereo images by Fast-FoundationStereo~\cite{wen2025fastfoundationstereo}.

%% file: sec/4_experiments_v3.tex
\section{Experiments}
\label{sec:experiments}

\subsection{Overview}
\label{sec:setup}
\label{sec:exp-overview}

Our goal is to evaluate the following claims.
\textbf{Claim~1:} PACT yields policies with a higher success rate on unseen scenes than existing methods that generate reference motions from the same demonstrations.
\textbf{Claim~2:} Composing demonstrated contact sequences yields a higher success rate than existing methods on scenes that need longer sequences than any demonstration.
\textbf{Claim~3:} With only a few demonstrations, learning the paths and assigning time afterward yields references with a higher success rate than learning the paths and their timing together.
\textbf{Claim~4:} Policies trained on PACT's references in simulation transfer to a physical humanoid.

We compare PACT with three baselines: the demonstrations alone and two existing methods for generating reference motions from them.
\emph{Demo-only} uses only the demonstrations on their original scenes.
\emph{OmniRetarget}~\cite{yang2025omniretarget} adapts each demonstration to a new scene but keeps its original contact sequence, whereas PACT plans the contacts for each scene.
\emph{MGMT}~\cite{zhang2026wholebody} learns to generate whole-body motions for new scenes, whereas PACT learns only the paths of five effectors and solves for the rest.
To compare MGMT with PACT on the same few demonstrations, we train its generator with PACT's augmentation but without the data enlargement of the original method.
We also give it PACT's planned contacts and replace its height scan with voxels.

\begin{figure}[t]
\centering
\includegraphics[width=\columnwidth]{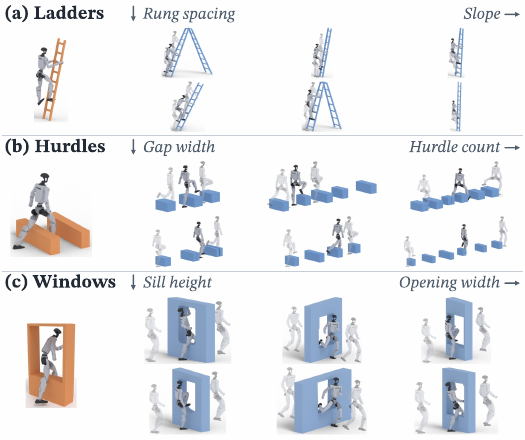}
\caption{PACT generates 90 ladder references from three demonstrations, 60 hurdle references from six, and 60 window references from one. Each panel shows one source demonstration in orange and six generated references in blue.}
\label{fig:scene-diversity}
\end{figure}

All methods start from the same six hurdle, one window, and three ladder demonstrations, 2.4 minutes in total (Figure~\ref{fig:scene-diversity}).
For each method and scene class, we train a teacher and a student on that method's reference motions, with three seeds.
We evaluate the references and the teacher on the training scenes, and the student on unseen layouts.
These layouts vary the number, height, and gap of the hurdles, the size and shape of the window, and the slope and rung spacing of the ladder.
A reference or a policy trial succeeds when the robot clears every hurdle, passes through the window, or climbs to the target rung and back, and ends upright at the goal.

\subsection{Policy Generalization Across Scenes}
\label{sec:sim}
\label{sec:ref-execution}

\begin{table}[t]
\caption{Success rate (\%) of each method's student on unseen layouts: mean $\pm$ standard deviation over three seeds. \emph{Length}: courses of one to six hurdles. \emph{Height/gap}: two-hurdle courses of varying height and gap. Bold: highest mean.}
\label{tab:coverage}
\centering\footnotesize
\setlength{\tabcolsep}{0pt}
\newcommand{\sd}[1]{{\scriptsize\color{black!60}$\pm$#1}}
\begin{tabular*}{\columnwidth}{@{}l@{\extracolsep{\fill}}r@{\extracolsep{2.5pt}}l@{\extracolsep{\fill}}r@{\extracolsep{2.5pt}}l@{\extracolsep{\fill}}r@{\extracolsep{2.5pt}}l@{\extracolsep{\fill}}r@{\extracolsep{2.5pt}}l@{}}
\toprule
& \multicolumn{4}{c}{Hurdle courses} & & & & \\
\cmidrule{2-5}
Method & \multicolumn{2}{c}{Length (1--6)} & \multicolumn{2}{c}{Height/gap} & \multicolumn{2}{c}{Windows} & \multicolumn{2}{c}{Ladders} \\
\midrule
Demo-only & 8.0 & \sd{1.1} & 10.3 & \sd{3.8} & 13.4 & \sd{12.1} & 8.0 & \sd{1.3} \\
MGMT & 10.5 & \sd{5.0} & 1.2 & \sd{1.5} & \textbf{98.7} & \sd{0.3} & 0.7 & \sd{0.6} \\
OmniRetarget & 35.5 & \sd{7.9} & 68.8 & \sd{2.7} & 95.5 & \sd{5.2} & 44.4 & \sd{3.4} \\
PACT & \textbf{98.8} & \sd{0.6} & \textbf{99.0} & \sd{0.3} & 98.2 & \sd{1.1} & \textbf{73.0} & \sd{6.0} \\
\bottomrule
\end{tabular*}
\end{table}

To validate Claim~1, we compare the students on unseen layouts of the three scene classes (Table~\ref{tab:coverage}) and explain the differences through the references and teachers on the training scenes (Table~\ref{tab:references}).
PACT's students achieve the highest success rate on hurdle courses (98.8\% and 99.0\%) and on ladders (73.0\%), in every seed.
On windows, the three methods that generate references are similar (MGMT 98.7\%, PACT 98.2\%, OmniRetarget 95.5\%).
Here all three return a reference that reaches the goal on every training window, although one OmniRetarget teacher succeeds on only 30.0\% of them.
Demo-only's students succeed in at most 13.4\% of trials in all four tests, even though its teachers succeed on all the demonstrations.
MGMT's students succeed in at most 10.5\% of trials on hurdle courses and ladders: even with the planned contacts as input, none of its hurdle references clears every hurdle, and its ladder teachers succeed on only 1.1\% of the training scenes.

\input{fig/coverage}

\begin{table}[t]
\caption{Share of training scenes (\%) on which each method's reference and teacher succeed (teacher: mean $\pm$ standard deviation over three seeds).}
\label{tab:references}
\centering\footnotesize
\setlength{\tabcolsep}{0pt}
\newcommand{\sd}[1]{{\scriptsize\color{black!60}$\pm$#1}}
\begin{tabular*}{\columnwidth}{@{}l@{\extracolsep{\fill}}l@{\extracolsep{\fill}}r@{\extracolsep{\fill}}r@{\extracolsep{2.5pt}}l@{}}
\toprule
Method & Training scenes & Reference & \multicolumn{2}{c@{}}{Teacher} \\
\midrule
\multicolumn{5}{@{}l}{\emph{Hurdle}}\\
Demo-only & 6 original demos & 100.0 & 100.0 & \sd{0.0} \\
MGMT & 60 with 3--6 hurdles & 0.0 & 0.0 & \sd{0.0} \\
OmniRetarget & 60 with 1--2 hurdles & 100.0 & 100.0 & \sd{0.0} \\
PACT & 60 with 3--6 hurdles & 100.0 & 100.0 & \sd{0.0} \\
\midrule
\multicolumn{5}{@{}l}{\emph{Window}}\\
Demo-only & 1 original demo & 100.0 & 100.0 & \sd{0.0} \\
MGMT & 60 generated & 100.0 & 100.0 & \sd{0.0} \\
OmniRetarget & 60 generated & 100.0 & 76.7 & \sd{40.4} \\
PACT & 60 generated & 100.0 & 100.0 & \sd{0.0} \\
\midrule
\multicolumn{5}{@{}l}{\emph{Ladder}}\\
Demo-only & 3 original demos & 100.0 & 100.0 & \sd{0.0} \\
MGMT & 90 generated & 26.7 & 1.1 & \sd{1.9} \\
OmniRetarget & 90 generated & 93.3 & 60.0 & \sd{1.1} \\
PACT & 90 generated & 100.0 & 93.0 & \sd{7.9} \\
\bottomrule
\end{tabular*}
\end{table}

On hurdle courses, OmniRetarget's references and teachers succeed on every training course.
These courses have only one or two hurdles, however, because OmniRetarget keeps the contact sequence of a demonstration, and its students fall behind on longer courses (Section~\ref{sec:hurdle-sequence}).
On ladders, its teachers succeed on 60.0\% of the training scenes against 93.0\% for PACT's, and the students differ most at slopes of $75^\circ$ and above (29.9\% against 79.5\%, Figure~\ref{fig:coverage}).
These results indicate that PACT yields policies with a higher success rate than existing methods on unseen scenes, by generating references that are tracked successfully across diverse training scenes.

\subsection{Extending Demonstrated Contact Sequences}
\label{sec:hurdle-sequence}

\begin{figure}[t]
\centering
\includegraphics[width=\columnwidth]{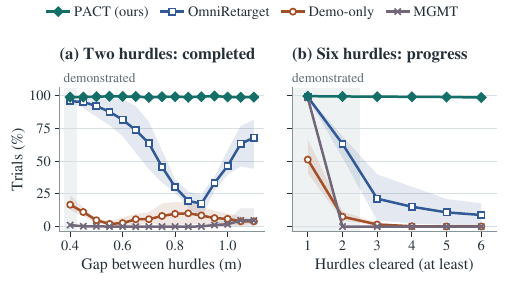}
\caption{Hurdle traversal beyond the demonstrated courses. (a) Share of two-hurdle trials completed at each gap. (b) Share of six-hurdle trials that clear the first $k$ hurdles. Lines show means over three seeds and bands the range of the seeds. Gray marks what the demonstrations contain.}
\label{fig:hurdle-sequence}
\end{figure}

To validate Claim~2, we test the hurdle students on courses that need a longer contact sequence than the demonstrations, which cross at most two hurdles about 40\,cm apart.
We widen the gap between two hurdles from 40 to 110\,cm, which takes more steps between them (Figure~\ref{fig:hurdle-sequence}a), and we extend the courses to six hurdles with gaps in the same range, which takes more crossings (Figure~\ref{fig:hurdle-sequence}b).

Demo-only's students complete at most 16.7\% of the two-hurdle trials at any gap, and MGMT's at most 4.7\%.
PACT's students complete at least 98.7\% at every gap, whereas OmniRetarget's fall from 95.9\% at 40\,cm to 17.5\% at 90\,cm.
PACT's students add steps as the gap widens, most often taking two between the hurdles at 40\,cm, three at 60\,cm, and four from 75 to 110\,cm.
OmniRetarget's students, whose references keep the original contact sequence, instead place only one foot in the gap in more than 70\% of trials up to 85\,cm.
The other foot must then clear both hurdles in a single swing, and as the gap widens it fails to clear the second one.
From 100\,cm, they walk across the gap, and the rate recovers to 68.0\% at 110\,cm.

On the six-hurdle courses, MGMT's students almost never clear the second hurdle, and Demo-only's clear the third in 1.6\% of trials.
PACT's students clear all six hurdles in 98.6\% of trials, whereas OmniRetarget's clear the second in 63.2\%, the third in 21.3\%, and all six in 8.9\%.
These results indicate that composing demonstrated contact sequences yields a higher success rate than existing methods on scenes that need longer sequences than any demonstration.

\subsection{Time Assignment and Reference Tracking}
\label{sec:components}

To validate Claim~3, we compare PACT with a \emph{direct model}, which learns the timing together with the paths (Section~\ref{sec:ik}).
At each time step, it predicts the next positions of the five effectors from their recent motion, the scene, and PACT's planned contacts.
It is trained on the same augmented demonstrations as PACT.
We test both on the 60 hurdle courses and on 90 ladders with climbs up to rung nine.
The demonstrations climb only to rung three.

PACT's references succeed on all 60 courses and all 90 ladders, whereas the direct model's succeed on 15 courses (25.0\%) and 33 ladders (36.7\%).
On hurdle courses, a foot does not clear a hurdle in all 45 of the direct model's failed references.
On ladders, the descent ends before both feet reach the floor in 55 of its 57 failed references.
In 56 of the 57, a hand makes contact before a foot that precedes it in the contact plan.
Teachers trained on PACT's references succeed on 100.0\% of the courses and $80.7\pm11.1$\% of the ladders, whereas those trained on the direct model's succeed on $18.9\pm2.5$\% and $24.8\pm1.7$\%.

The direct model must learn the paths and their timing together from a few demonstrations, which makes it hard to adapt its motion to a new scene.
From the same demonstrations, PACT learns only the paths, and takes the contact order from the plan and the durations from a rule.
These results indicate that, with only a few demonstrations, learning the paths and assigning time afterward yields references with a higher success rate than learning the paths and their timing together.

\subsection{Real-World Transfer}
\label{sec:real}

To validate Claim~4, we deploy PACT's students on a Unitree G1.
Each student is trained entirely in simulation and runs without a reference motion.
It receives only onboard stereo depth, proprioception, and an operator's walk/stop signal, plus an up/down signal on the ladder that tells it when to turn back.
We test each scene class on one layout with five trials.

The robot succeeds in all five trials in every scene class (Figure~\ref{fig:teaser}).
It clears three hurdles separated by a short and a long gap, one more than in any demonstration.
It leans through the window while stepping over the sill.
On the ladder, it climbs to the third rung and returns to the floor.
These trials indicate that the students transfer from simulation to hardware.

%% file: fig/coverage.tex
\begin{figure*}[t]
\centering
\includegraphics[width=\textwidth,trim=0 2.5bp 0 7bp,clip]{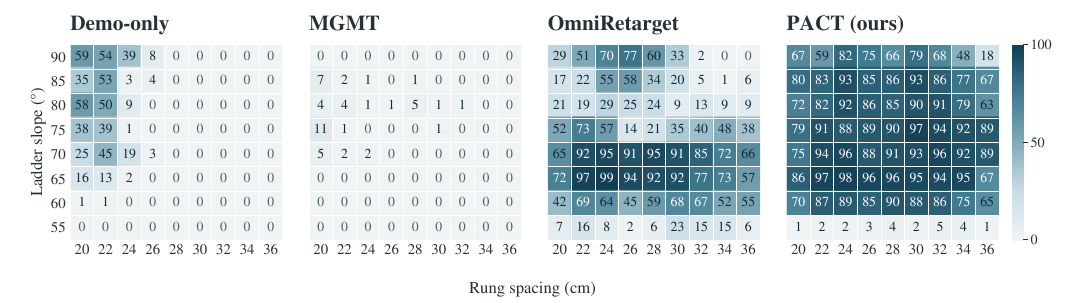}
\caption{Success rate (\%) of each method's student on unseen ladders, by slope and rung spacing.
Each cell is the mean over 20 ladders and three seeds.
The demonstrations have a rung spacing of 22\,cm and slopes of $70^\circ$, $78^\circ$, and $90^\circ$.}
\label{fig:coverage}
\end{figure*}

%% file: sec/5_discussion.tex
\section{Conclusion}
\label{sec:conclusion}

PACT bootstraps a few demonstrations into reference motions for many training scenes of the same class.
To reuse the demonstrations across scenes, it represents a motion as a sequence of contacts and the paths of the hands, feet, and root between them, rather than as whole-body poses.
For each scene, PACT plans the contacts and predicts the paths, then constructs a whole-body motion from them.
Policies trained on these references traverse diverse unseen scenes, including scenes that need a longer contact sequence than any demonstration contains, and transfer to a real Unitree G1 using only onboard sensing.

A limitation of PACT is that it cannot find a contact strategy that no demonstration contains.
Its references are also kinematic, so their dynamic feasibility is not guaranteed.
They may also contain collisions, because the direction field does not guarantee collision-free paths.
Future work includes generating dynamically feasible reference motions and finding contact strategies beyond the demonstrations, for example with language-model planners~\cite{taouil2026motiondisco,kim2026cotamp}.

%% file: main.bbl
\begin{thebibliography}{10}
\providecommand{\url}[1]{#1}
\csname url@samestyle\endcsname
\providecommand{\newblock}{\relax}
\providecommand{\bibinfo}[2]{#2}
\providecommand{\BIBentrySTDinterwordspacing}{\spaceskip=0pt\relax}
\providecommand{\BIBentryALTinterwordstretchfactor}{4}
\providecommand{\BIBentryALTinterwordspacing}{\spaceskip=\fontdimen2\font plus
\BIBentryALTinterwordstretchfactor\fontdimen3\font minus
  \fontdimen4\font\relax}
\providecommand{\BIBforeignlanguage}[2]{{%
\expandafter\ifx\csname l@#1\endcsname\relax
\typeout{** WARNING: IEEEtran.bst: No hyphenation pattern has been}%
\typeout{** loaded for the language `#1'. Using the pattern for}%
\typeout{** the default language instead.}%
\else
\language=\csname l@#1\endcsname
\fi
#2}}
\providecommand{\BIBdecl}{\relax}
\BIBdecl

\bibitem{peng2018deepmimic}
X.~B. Peng, P.~Abbeel, S.~Levine, and M.~van~de Panne, ``{DeepMimic}:
  Example-guided deep reinforcement learning of physics-based character
  skills,'' \emph{ACM Transactions on Graphics}, vol.~37, no.~4, pp.
  143:1--143:14, 2018.

\bibitem{wu2026php}
Z.~Wu \emph{et~al.}, ``Perceptive humanoid parkour: Chaining dynamic human
  skills via motion matching,'' in \emph{Robotics: Science and Systems}, 2026.

\bibitem{chen2026llp}
H.~Chen \emph{et~al.}, ``{Light-Loco-Parkour}: Versatile perceptive whole-body
  locomotion via multi-skill distillation,'' arXiv:2608.02653, 2026.

\bibitem{zhao2026ladderman}
S.~Zhao \emph{et~al.}, ``{LadderMan}: Learning humanoid perceptive ladder
  climbing,'' in \emph{Proceedings of the 10th Conference on Robot Learning},
  2026.

\bibitem{luo2025sonic}
Z.~Luo \emph{et~al.}, ``{SONIC}: Supersizing motion tracking for natural
  humanoid whole-body control,'' \emph{Science Robotics}, vol.~11, no. 117,
  2026, {Art. no.} eaed4592.

\bibitem{xu2025parc}
M.~Xu, Y.~Shi, K.~Yin, and X.~B. Peng, ``{PARC}: Physics-based augmentation
  with reinforcement learning for character controllers,'' in \emph{ACM
  SIGGRAPH 2025 Conference Papers}, 2025.

\bibitem{ma2026passage}
Y.~Ma \emph{et~al.}, ``{PASSAGE}: Scaling scene-aligned motion learning for
  perceptive humanoid traversal in cluttered environments,'' arXiv:2609.18732,
  2026.

\bibitem{zhang2026wholebody}
Z.~Zhang \emph{et~al.}, ``Learning whole-body humanoid locomotion via motion
  generation and motion tracking,'' \emph{IEEE Robotics and Automation
  Letters}, vol.~11, no.~9, pp. 10\,194--10\,201, 2026.

\bibitem{yang2025omniretarget}
L.~Yang \emph{et~al.}, ``{OmniRetarget}: Interaction-preserving data generation
  for humanoid whole-body loco-manipulation and scene interaction,'' in
  \emph{2026 IEEE International Conference on Robotics and Automation (ICRA)},
  2026, pp. 11\,691--11\,698.

\bibitem{khansari2011seds}
S.~M. Khansari-Zadeh and A.~Billard, ``Learning stable nonlinear dynamical
  systems with {Gaussian} mixture models,'' \emph{IEEE Transactions on
  Robotics}, vol.~27, no.~5, pp. 943--957, 2011.

\bibitem{nawaz2024neuralode}
F.~Nawaz, T.~Li, N.~Matni, and N.~Figueroa, ``Learning complex motion plans
  using neural {ODE}s with safety and stability guarantees,'' in \emph{2024
  IEEE International Conference on Robotics and Automation (ICRA)}, 2024, pp.
  17\,216--17\,222.

\bibitem{carpentier2018multicontact}
J.~Carpentier and N.~Mansard, ``Multicontact locomotion of legged robots,''
  \emph{IEEE Transactions on Robotics}, vol.~34, no.~6, pp. 1441--1460, 2018.

\bibitem{zhuang2024parkour}
Z.~Zhuang, S.~Yao, and H.~Zhao, ``Humanoid parkour learning,'' in
  \emph{Proceedings of the 8th Conference on Robot Learning}, vol. 270.\hskip
  1em plus 0.5em minus 0.4em\relax PMLR, 2024, pp. 1975--1991.

\bibitem{wang2025beamdojo}
H.~Wang \emph{et~al.}, ``{BeamDojo}: Learning agile humanoid locomotion on
  sparse footholds,'' in \emph{Robotics: Science and Systems}, 2025.

\bibitem{xue2026collisionfree}
H.~Xue \emph{et~al.}, ``Collision-free humanoid traversal in cluttered indoor
  scenes,'' \emph{IEEE Robotics and Automation Letters}, vol.~11, no.~8, pp.
  9183--9190, 2026.

\bibitem{wang2026apex}
Y.~Wang \emph{et~al.}, ``{APEX}: Learning adaptive high-platform traversal for
  humanoid robots,'' in \emph{2026 IEEE/RSJ International Conference on
  Intelligent Robots and Systems (IROS)}, 2026, pp. 7812--7819.

\bibitem{zhuang2026wholebodyparkour}
Z.~Zhuang, S.~Zhu, M.~Zhao, and H.~Zhao, ``Deep whole-body parkour,''
  arXiv:2601.07701, 2026.

\bibitem{wang2026vlk}
Y.-J. Wang \emph{et~al.}, ``{VLK}: Learning humanoid loco-manipulation from
  synthetic interactions in reconstructed scenes,'' in \emph{Proceedings of the
  10th Conference on Robot Learning}, 2026.

\bibitem{olkin2026generate}
Z.~Olkin, W.~D. Compton, and A.~D. Ames, ``Generate, track, improve: Perceptive
  multi-skill humanoid locomotion with {RL}-fine-tuned motion generators,''
  arXiv:2609.31577, 2026.

\bibitem{jayanti2026higennto}
L.~Jayanti, K.~Yamazaki, Y.~Shibata, K.~Amaya, and K.~Fragkiadaki,
  ``{HIGenNTO}: Scalable humanoid interaction generation via noise-space
  trajectory optimization,'' arXiv:2609.22611, 2026.

\bibitem{wang2026perceptivebfm}
Z.~Wang \emph{et~al.}, ``Perceptive behavior foundation model: Adapting human
  motion priors to robot-centric terrain,'' in \emph{Proceedings of the 10th
  Conference on Robot Learning}, 2026.

\bibitem{ho2010interaction}
E.~S.~L. Ho, T.~Komura, and C.-L. Tai, ``Spatial relationship preserving
  character motion adaptation,'' \emph{ACM Transactions on Graphics}, vol.~29,
  no.~4, pp. 33:1--33:8, 2010.

\bibitem{lin2026humanoidmimicgen}
K.~Lin \emph{et~al.}, ``{HumanoidMimicGen}: Data generation for
  loco-manipulation via whole-body planning,'' in \emph{Proceedings of the 10th
  Conference on Robot Learning}, 2026.

\bibitem{escande2013contact}
A.~Escande, A.~Kheddar, and S.~Miossec, ``Planning contact points for humanoid
  robots,'' \emph{Robotics and Autonomous Systems}, vol.~61, no.~5, pp.
  428--442, 2013.

\bibitem{vaillant2016ladder}
J.~Vaillant \emph{et~al.}, ``Multi-contact vertical ladder climbing with an
  {HRP-2} humanoid,'' \emph{Autonomous Robots}, vol.~40, no.~3, pp. 561--580,
  2016.

\bibitem{gonzalez2026confined}
C.~Gonzalez and L.~Sentis, ``Whole-body planning for humanoids navigating
  confined spaces via self-collision avoidance references,'' arXiv:2608.10220,
  2026.

\bibitem{taouil2026motiondisco}
I.~Taouil \emph{et~al.}, ``{MotionDisco}: Motion discovery for extreme humanoid
  loco-manipulation,'' in \emph{Proceedings of the 10th Conference on Robot
  Learning}, 2026.

\bibitem{kim2026cotamp}
W.~Kim and J.~Hwangbo, ``{CoTAMP}: Cooperative task and motion planning for
  quadruped robots with large language models,'' arXiv:2611.33911, 2026.

\bibitem{yu2026omnicontact}
R.~Yu \emph{et~al.}, ``{OmniContact}: Chaining meta-skills via contact flow for
  generalizable humanoid loco-manipulation,'' in \emph{Proceedings of the 10th
  Conference on Robot Learning}, 2026.

\bibitem{zhang2024wococo}
C.~Zhang, W.~Xiao, T.~He, and G.~Shi, ``{WoCoCo}: Learning whole-body humanoid
  control with sequential contacts,'' in \emph{Proceedings of the 8th
  Conference on Robot Learning}, vol. 270.\hskip 1em plus 0.5em minus
  0.4em\relax PMLR, 2024, pp. 455--472.

\bibitem{he2026attention}
J.~He \emph{et~al.}, ``Humanoid mobility via attention-based contacts,''
  arXiv:2610.31608, 2026.

\bibitem{tonneau2016contact}
S.~Tonneau, R.~A. Al-Ashqar, J.~Pettr{\'e}, T.~Komura, and N.~Mansard,
  ``Character contact re-positioning under large environment deformation,''
  \emph{Computer Graphics Forum}, vol.~35, no.~2, pp. 127--138, 2016.

\bibitem{kang2017contactgraph}
C.~Kang and S.-H. Lee, ``Multi-contact locomotion using a contact graph with
  feasibility predictors,'' \emph{ACM Transactions on Graphics}, vol.~36,
  no.~2, pp. 22:1--22:14, 2017.

\bibitem{wu2024ptv3}
X.~Wu \emph{et~al.}, ``{Point Transformer V3}: Simpler, faster, stronger,'' in
  \emph{Proceedings of the IEEE/CVF Conference on Computer Vision and Pattern
  Recognition (CVPR)}, 2024, pp. 4840--4851.

\bibitem{ross2011dagger}
S.~Ross, G.~Gordon, and D.~Bagnell, ``A reduction of imitation learning and
  structured prediction to no-regret online learning,'' in \emph{Proceedings of
  the Fourteenth International Conference on Artificial Intelligence and
  Statistics}, vol.~15.\hskip 1em plus 0.5em minus 0.4em\relax PMLR, 2011, pp.
  627--635.

\bibitem{schulman2017ppo}
J.~Schulman, F.~Wolski, P.~Dhariwal, A.~Radford, and O.~Klimov, ``Proximal
  policy optimization algorithms,'' arXiv:1707.06347, 2017.

\bibitem{wen2025fastfoundationstereo}
B.~Wen, S.~Dewan, and S.~Birchfield, ``{Fast-FoundationStereo}: Real-time
  zero-shot stereo matching,'' in \emph{Proceedings of the IEEE/CVF Conference
  on Computer Vision and Pattern Recognition (CVPR)}, 2026, pp. 7513--7524.

\end{thebibliography}
